\documentclass[pdflatex,sn-nature]{sn-jnl}%
\usepackage[T1]{fontenc}

\usepackage{graphicx}%
\usepackage{multirow}%
\usepackage{amsmath,amssymb,amsfonts}%
\usepackage{booktabs}%
\usepackage{array}%
\usepackage{longtable}%
\usepackage{pdflscape}
\usepackage{placeins}
\usepackage{xcolor}%
\usepackage{textcomp}%
\usepackage{tikz}%
\usetikzlibrary{arrows.meta,backgrounds,calc,fit,positioning}
\usepackage{manyfoot}

\makeatletter
\def\fnum@figure{{\bfseries\figurename\space\thefigure\space\textbar}}
\def\fnum@table{{\bfseries\tablename\space\thetable\space\textbar}}
\makeatother%

\unnumbered

\newcommand{\vBootReps}{4000}
\newcommand{\vTenCuratedCohort}{540}
\newcommand{\vTenCuratedDropped}{4}
\newcommand{\vTenCasesWithDermoscopic}{544}
\newcommand{\vTenNumPredict}{8{,}192}
\newcommand{\vExtPhTwoN}{200}
\newcommand{\vExtPhTwoMel}{40}
\newcommand{\vGtVlmFeatBest}{vascular structures}
\newcommand{\vGtVlmFeatBestVal}{90\%}
\newcommand{\vGtVlmFeatWorst}{pigmentation}
\newcommand{\vGtVlmFeatWorstVal}{34\%}
\newcommand{\TraceM}{TRACE-Mel}
\newcommand{\vBenchQwenIadAuroc}{0.923}
\newcommand{\vBenchQwenPhTwoAuroc}{0.962}
\newcommand{\vBenchQwenDermTwelveAuroc}{0.980}
\newcommand{\vDeployVlmSec}{26.6}
\newcommand{\vDeployRetSec}{0.4}
\newcommand{\vDeployArbSec}{11.8}
\newcommand{\vLocalGpu}{RTX 4090}
\newcommand{\vLocalVram}{23}
\newcommand{\vSevenDecisionCount}{3,780}
\newcommand{\vSevenFeatureAgreementPrecise}{64.3\%}
\newcommand{\vModifiedTdsMaePrecise}{1.195}

\begin{document}

\title[TRACE-Mel training-free multi-evidence melanoma assessment]{TRACE-Mel: a training-free multi-evidence AI framework for explainable and auditable melanoma assessment}

\author*[1]{\fnm{Ping-Cheng} \sur{Ku}}\email{pku1@jh.edu}
\author[5]{\fnm{Wei-Lun} \sur{Huang}}
\author[2]{\fnm{Giuseppe} \sur{Argenziano}}
\author[5]{\fnm{Davood} \sur{Tashayyod}}
\author[3,4]{\fnm{Mehran} \sur{Armand}}
\affil[1]{\orgname{Department of Computer Science, Johns Hopkins University}, \orgaddress{\city{Baltimore}, \postcode{21218}, \country{USA}}}
\affil[2]{\orgname{Department of Mental and Physical Health and Preventive Medicine, University of Campania ``Luigi Vanvitelli''}, \orgaddress{\city{Naples}, \postcode{80138}, \country{Italy}}}
\affil[3]{\orgname{Institute for Integrative and Innovative Research, University of Arkansas}, \orgaddress{\city{Fayetteville}, \state{AR}, \postcode{72701}, \country{USA}}}
\affil[4]{\orgdiv{Department of Mechanical Engineering}, \orgname{University of Arkansas}, \orgaddress{\city{Fayetteville}, \state{AR},\postcode{72701}, \country{USA}}}
\affil[5]{\orgname{Lumo Imaging}, \orgaddress{\city{Rockville}, \state{MD}, \postcode{20850}, \country{USA}}}

\abstract{
Existing melanoma classification systems often output a malignancy score without transparent supporting evidence for clinical review. In this work, we propose TRACE-Mel (Training-free Reconciliation Across Complementary Evidence for Melanoma), a framework combining dermoscopic descriptions, quantitative lesion measurements, retrieved similar cases, and pretrained classifier predictions. A local language model combines these sources into a diagnostic assessment and grounded explanation. We retrospectively evaluated binary melanoma versus non-melanoma classification across the Interactive Atlas of Dermoscopy, PH2, and a curated DERM12345 cohort. Without updating model weights or tuning prompts on the target cohorts, TRACE-Mel achieved AUROCs of \vBenchQwenIadAuroc, \vBenchQwenPhTwoAuroc, and \vBenchQwenDermTwelveAuroc, respectively. Furthermore, the fully local pipeline ensures that patient images and derived clinical evidence never leave institutional infrastructure. These findings support further evaluation of TRACE-Mel as a privacy-preserving, clinician-facing aid for melanoma assessment.}

\maketitle

\section{Introduction}\label{sec:intro}
Early detection and timely treatment are essential for improving outcomes in melanoma \cite{arnold2022global,okobi2024trends}. Recently, advances in deep learning have shown that these systems can perform strongly on dermoscopy benchmarks while providing matching or better performance than trained dermatologists under controlled conditions \cite{esteva2017dermatologist,haenssle2018man,ha2020siim}. However, translating this to clinical practice remains difficult, as the performance of these models often declines under domain shift. For instance, the best solution in one dermoscopy challenge reached only 58.8\% balanced accuracy on BCN20000 \cite{bcn20000}, a dataset that reflects realistic clinical images \cite{combalia2022isic}, while an International Skin Imaging Collaboration (ISIC) artificial intelligence (AI) algorithm that performed well in experimental studies was significantly inferior when compared with specialists’ diagnoses \cite{menzies2023realworld}. Another critical issue in classification models is that they provide little auditable reasoning due to their black-box nature \cite{omiye2023principlesapplicationsfutureaiindermatology,wu2022skincancerreview,murad2024xaireview}. Post-hoc explanation methods applied may identify image features and regions associated with a prediction, but they are unlikely to support patient-level decision-making \cite{ghassemi2021falsehope}.  

In dermatology, clinical assessment does not depend on any single signal. To make an accurate skin lesion assessment, dermatologists usually combine visible dermoscopic structures, pattern analysis, quantitative analysis (e.g. asymmetry, border, color and differential structures (ABCD) criteria \cite{nachbar1994abcd}), while also comparing the lesion with known benign and malignant patterns or previously encountered cases \cite{argenziano2011sevenpoint}. This multi-evidence assessment has recently been applied to medical fields where complementary sources of information are utilized to improve prediction results. A review paper by Schouten D. et al. shows that multi-modal models achieved an average area under the curve (AUC) improvement of 6.2 percentage points over their uni-modal counterparts across 432 studies \cite{schouten2025multimodal}. These multi-modal models and generalist foundation medical models utilize various complementary information by learning across or jointly processing different modalities for more accurate analysis\cite{acosta2022multimodal,moor2023generalist}. In dermatology, PanDerm is a vision foundation model pretrained on large multi-institutional collections spanning multiple imaging modalities \cite{yan2025panderm,gui2024foundation}, while SkinGPT-4 is a fine-tuned multimodal large language model (LLM) that produces natural-language lesion descriptions \cite{zhou2024skingpt4}. However, the design of these models does not inherently provide verifiable responses for accurate performance evaluation. Moreover, general-purpose multimodal models asked to directly perform dermoscopic image classification show weaker accuracy than specialists and in-domain black-box models \cite{boostani2026mllm}.

To bridge the gap between clinical and computational assessment, we aim to develop a computational analog of the skin lesion analysis process where the diagnosis and its explanation are synthesized through multiple pieces of evidence. A learned convolutional neural network (CNN) or Transformer classifier can provide lesion malignancy estimation as a probability; a vision-language model (VLM) can report visible dermoscopic features; deterministic image analysis can quantify various lesion properties; similar-case retrieval can supply diagnosed precedent cases for comparison. These outputs are functionally heterogeneous but can all be formulated as text-based records. This \emph{multi-evidence} setup is different from conventional multi-modal ones, as we not only process multiple forms of information but we also retain what each source contributes before this evidence bundle is combined into a final lesion assessment.

Recently, online challenges, public dataset releases and component studies in skin-lesion research have made this multi-evidence formulation much more feasible but with some limitations. For example, CNN and Transformer models provide strong classification capability, but they are sensitive to image acquisition conditions, artifacts, patient skin type and some shortcut features \cite{oloruntoba2022generalizability,dermbias2025,daneshjou2022disparities,winkler2019markings}. Concept-based systems like DermX and MONET can provide dermatology features instead of only a class score \cite{jalaboi2023dermx,kim2024monet} and medical VLMs can describe visual features using natural language for users or for downstream modules \cite{li2023llavamedtraininglargelanguageandvisionassistantbiomedicine}. However, these methods can still suffer from model hallucination \cite{gu2025medvh}. Structured dermoscopic criteria such as the ABCD rule, two-step algorithm and the seven-point checklist allow explicit lesion-characteristic annotation \cite{nachbar1994abcd,argenziano2003consensus,argenziano2011sevenpoint}, but these methods usually rely on accurate segmentation and operational definitions. Similar-case retrieval compares a lesion with diagnosed precedents, but its performance still depends on the selected embedding model and reference database \cite{moon2025retrieval}. Therefore, establishing distinct evidence profiles is critical for cross-referencing and agreement analysis because individual components have their own limitations and are not sufficient by themselves \cite{tschandl2020collaboration,bienefeld2023xai}.

Some preliminary studies have begun to adopt such operations. DermAgent coordinates morphological description, dermoscopic concept annotation, disease prediction and retrieval from diagnosed cases and guidelines through a multimodal controller \cite{liu2026dermagent}. MedAgent-Pro combines retrieved diagnostic criteria with specialized tools for qualitative and quantitative visual analysis \cite{wang2025medagentpro}. Moon and Hong integrate images, metadata and retrieved neighbors for binary melanoma classification \cite{moon2025retrieval}. These studies establish the feasibility of multi-evidence-supported diagnosis. However, existing work does not simultaneously evaluate target-training-free melanoma discrimination across several cohorts, demonstrate fully local execution, and expose both the evidence inputs and final synthesis for inspection. We therefore propose a framework where four component channels write to a structured bundle and a text-only LLM arbiter reconciles their agreement and disagreement.

Our contributions are:
\begin{itemize}
\item \textbf{A target-training-free multi-evidence pipeline.} We did not train or fine-tune neural models or tune prompts on the evaluation cohorts in this study. The fully local configuration is evaluated on the Interactive Atlas of Dermoscopy (IAD), PH2 and DERM12345 and compared with external public-weight baselines across all three.
\item \textbf{A fully local deployment that respects patient privacy.} Open-weight evidence generators and arbitration run on one workstation, keeping patient images, derived text and identifiers off external services \cite{wiest2025pipeline}. Two online arbiters receive the same privacy-filtered text evidence only for comparison, not as a requirement of the local workflow.
\item \textbf{An explainable assessment rather than a score alone.} Each prediction is accompanied by visible lesion findings, quantitative measurements, similar diagnosed cases and a written explanation of agreement or disagreement among these sources. These separate records make the assessment inspectable: a reader can check the supplied evidence alongside the arbiter's stated explanation. The model used in the CNN classifier channel is also evaluated as a stand-alone black-box reference on matched images. As supporting validation, we compare generated evidence with clinician records where annotations permit and evaluate all fifteen non-empty subsets of the four implemented channels on three cohorts to measure how the configured arbiter uses each channel.
\end{itemize}
Together, these experiments test whether strong target-training-free performance, local deployment and an exposed evidence trail can coexist in one system.

\section{Results}\label{sec:results}

\subsection{Study overview and evaluation design}\label{sec:system}
We evaluated TRACE-Mel on \vTenCuratedCohort\ curated dermoscopic images from IAD, which is the same image collection released publicly as the seven-point (derm7pt) dataset \cite{kawahara2019derm7pt}. Our locally held IAD version includes additional dermatologist-recorded ABCD scores and total dermoscopy scores (TDS). The additional evaluation cohorts include the \vExtPhTwoN-image PH2 dataset and a 200-image DERM12345 subset (see \hyperref[sec:m-data]{Methods}). When reporting our evaluation results, DERM12345 refers to this subset. We did not train or fine-tune neural models or adjust prompts using these evaluation cohorts.

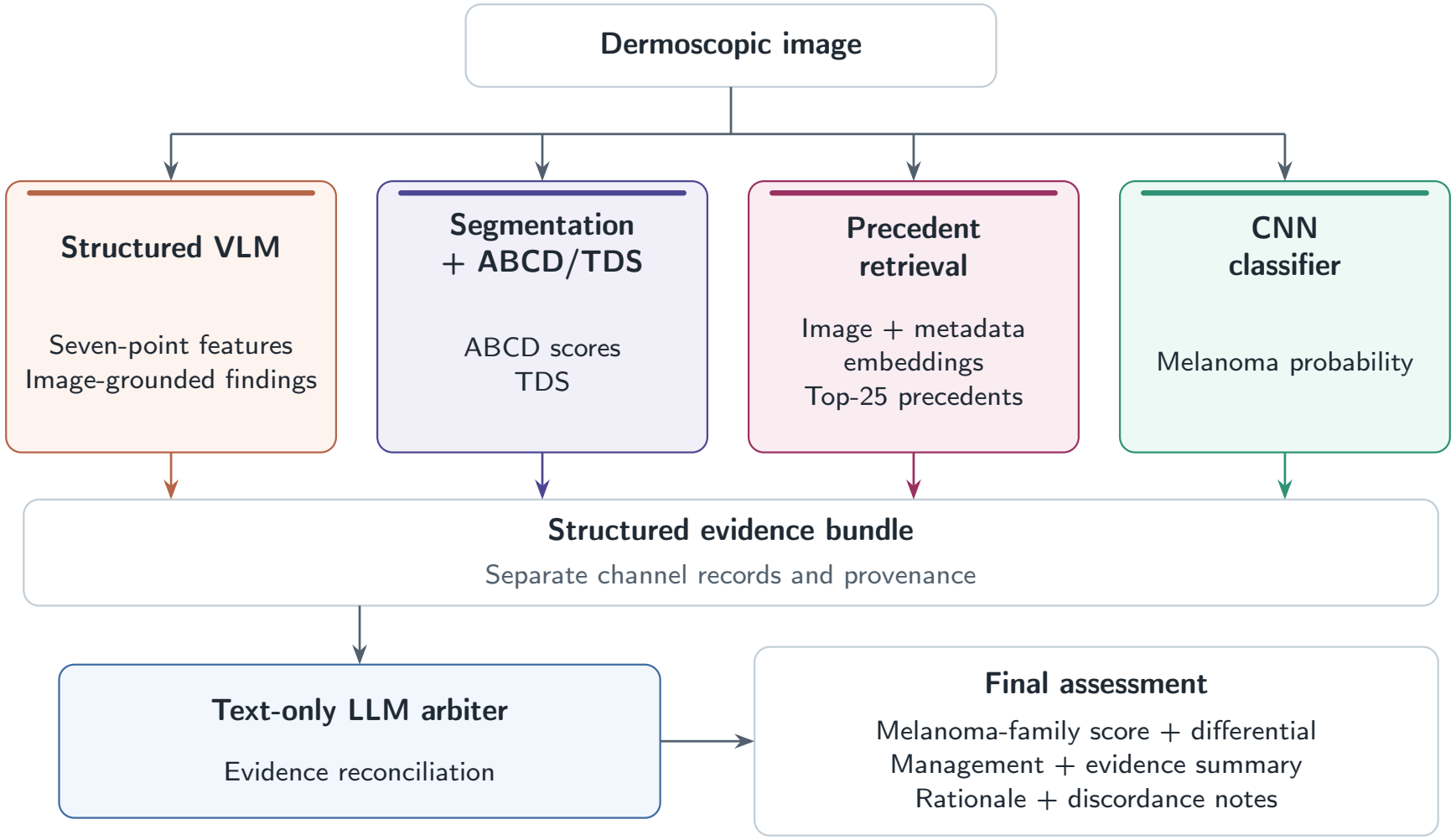
\begin{figure}[!htbp]
\centering
\resizebox{\linewidth}{!}{\begingroup
\definecolor{wfInk}{HTML}{1F2933}
\definecolor{wfMuted}{HTML}{52606D}
\definecolor{wfEdge}{HTML}{C3CED7}
\definecolor{wfVlm}{HTML}{EB6834}
\definecolor{wfAbcd}{HTML}{4A3AA7}
\definecolor{wfRet}{HTML}{C2185B}
\definecolor{wfCnn}{HTML}{1BAF7A}
\definecolor{wfArb}{HTML}{2A78D6}
\begin{tikzpicture}[x=1mm,y=1mm,
  wfcard/.style={draw=wfEdge, fill=white, line width=0.45pt,
    rounded corners=1.3mm, inner sep=0pt, outer sep=0pt},
  wfhead/.style={font=\sffamily\bfseries\fontsize{7.4}{9}\selectfont,
    text=wfInk, align=center, inner sep=0pt},
  wfbody/.style={font=\sffamily\fontsize{6.5}{8.2}\selectfont,
    text=wfInk, align=center, inner sep=0pt},
  wfline/.style={draw=wfMuted, line width=0.55pt, rounded corners=1mm},
  wfarrow/.style={wfline, -{Stealth[length=1.7mm,width=1.25mm]}}
]
  \path[use as bounding box] (0,4) rectangle (130,-68);
  \node[wfcard, minimum width=45mm, minimum height=7mm] (input) at (65,0) {};
  \node[wfhead] at (65,0) {Dermoscopic image};

  \node[wfcard, draw=wfVlm!65!wfMuted, fill=wfVlm!8,
    minimum width=28mm, minimum height=23mm] (vlm) at (17.5,-23) {};
  \node[wfcard, draw=wfAbcd!65!wfMuted, fill=wfAbcd!8,
    minimum width=28mm, minimum height=23mm] (abcd) at (49,-23) {};
  \node[wfcard, draw=wfRet!65!wfMuted, fill=wfRet!8,
    minimum width=28mm, minimum height=23mm] (retrieval) at (80.5,-23) {};
  \node[wfcard, draw=wfCnn!65!wfMuted, fill=wfCnn!8,
    minimum width=28mm, minimum height=23mm] (cnn) at (112,-23) {};
  \foreach \card/\colour in {vlm/wfVlm,abcd/wfAbcd,retrieval/wfRet,cnn/wfCnn} {
    \draw[draw=\colour!65!wfMuted, line width=1.3pt, line cap=round]
      ([xshift=2mm,yshift=-1mm]\card.north west) --
      ([xshift=-2mm,yshift=-1mm]\card.north east);
  }
  \node[wfhead, text width=25mm] at (17.5,-17) {Structured VLM};
  \node[wfhead, text width=25mm] at (49,-17) {Segmentation\\+ ABCD/TDS};
  \node[wfhead, text width=25mm] at (80.5,-17) {Precedent\\retrieval};
  \node[wfhead, text width=25mm] at (112,-17) {CNN\\classifier};
  \node[wfbody, text width=25mm] at (17.5,-27)
    {Seven-point features\\Image-grounded findings};
  \node[wfbody, text width=25mm] at (49,-27)
    {ABCD scores\\TDS};
  \node[wfbody, text width=25mm] at (80.5,-27)
    {Image + metadata\\embeddings\\Top-25 precedents};
  \node[wfbody, text width=25mm] at (112,-27)
    {Melanoma probability};

  \coordinate (fork) at (65,-7.5);
  \draw[wfline] (input.south) -- (fork);
  \draw[wfline] (17.5,-7.5) -- (112,-7.5);
  \foreach \card in {vlm,abcd,retrieval,cnn} {
    \draw[wfarrow] (\card.north |- fork) -- (\card.north);
  }

  \node[wfcard, minimum width=120mm, minimum height=9mm] (bundle) at (65,-43) {};
  \node[wfhead] at (65,-41) {Structured evidence bundle};
  \node[wfbody, text=wfMuted] at (65,-45)
    {Separate channel records and provenance};
  \foreach \card/\colour in {vlm/wfVlm,abcd/wfAbcd,retrieval/wfRet,cnn/wfCnn} {
    \draw[wfarrow, draw=\colour!65!wfMuted] (\card.south) -- (\card.south |- bundle.north);
  }

  \node[wfcard, draw=wfArb!50!wfMuted, fill=wfArb!6,
    minimum width=51mm, minimum height=13mm] (arbiter) at (33.5,-59) {};
  \node[wfhead] at (33.5,-56.5) {Text-only LLM arbiter};
  \node[wfbody] at (33.5,-61.5) {Evidence reconciliation};
  \node[wfcard, minimum width=58mm, minimum height=16mm] (assessment) at (96,-59) {};
  \node[wfhead] at (96,-54) {Final assessment};
  \node[wfbody, text width=54mm] at (96,-61)
    {Melanoma-family score + differential\\Management + evidence summary\\Rationale + discordance notes};
  \draw[wfarrow] (arbiter.north |- bundle.south) -- (arbiter.north);
  \draw[wfarrow] (arbiter.east) -- (assessment.west);
\end{tikzpicture}
\endgroup}
\caption{\textbf{TRACE-Mel workflow.} The workflow includes four evidence channels: VLM (orange), ABCD/TDS (purple), retrieval (magenta) and CNN classifier (green). Channel records are sent to text-only LLM arbitration for the final assessment. VLM, vision-language model; CNN, convolutional neural network; LLM, large language model; ABCD, asymmetry, border, color and diameter; TDS, total dermoscopy score.}
\label{fig:overall_pipeline}
\end{figure}

For each dermoscopic image, TRACE-Mel gathers four types of evidence: visual findings from a VLM, segmentation-derived ABCD measurements and a total dermoscopy score, retrieved examples of diagnosed lesions, and a melanoma score from a CNN classifier (Fig.~\ref{fig:overall_pipeline}). For this channel, we selected the ADAE (All Data Are Ext) CNN, using the image-only ensemble from the Society for Imaging Informatics in Medicine (SIIM)--ISIC 2020 challenge-winning solution \cite{ha2020siim}. We pinned its pretrained weights and inference configuration across evaluations, without training or fine-tuning on the evaluation cohorts. A text-only LLM arbiter uses this evidence to analyze and assess the lesion and provide reference diagnosis and management recommendations, noting agreement or conflict among the channels. The proposed deployment path is fully local.

We report four different results in this section, including the melanoma discrimination on all three cohorts, local versus online LLM arbitration, per-channel performance, and a channel ablation. The detailed protocols for them are in \hyperref[sec:m-benchmark]{Methods}.

\subsection{Binary melanoma classification across three cohorts}\label{sec:benchmark}
\begin{figure}[!htbp]
\centering
\includegraphics[width=\linewidth]{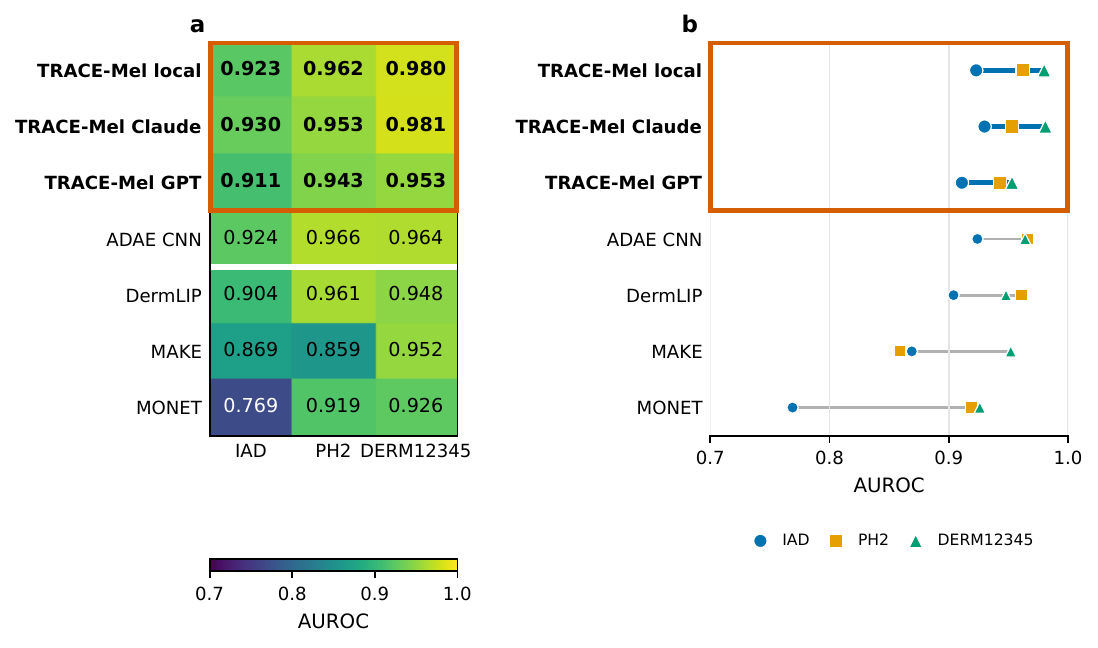}
\caption{\textbf{Training-free performance across three cohorts.} \textbf{a} AUROC heatmap for the evaluated methods on IAD, PH2 and DERM12345. \textbf{b} Each method's AUROCs across the three cohorts, with one marker per cohort. Orange outlines highlight all three proposed TRACE-Mel configurations (local, Claude and GPT) in both panels. Actual values are listed in Table~\ref{tab:training_free_benchmark}}
\label{fig:training_free_landscape}
\end{figure}

The fully local TRACE-Mel achieved an area under the receiver operating characteristic curve (AUROC) of \vBenchQwenIadAuroc\ on IAD, \vBenchQwenPhTwoAuroc\ on PH2 and \vBenchQwenDermTwelveAuroc\ on DERM12345 in our melanoma classification task (Table~\ref{tab:training_free_benchmark}; Fig.~\ref{fig:training_free_landscape}). These results show strong melanoma discrimination across three cohorts without cohort-specific neural-model training or prompt tuning. Table~\ref{tab:training_free_benchmark} also reports sensitivity and specificity at thresholds selected using Youden's $J$ (See \hyperref[sec:m-stats]{Methods}).

We evaluated public-weight baselines locally on the same three cohorts. TRACE-Mel had a higher observed AUROC than each external baseline on every cohort. These were not paired tests of superiority: some methods returned scores for different images, and inference protocols differed (Table~\ref{tab:training_free_benchmark}; \hyperref[sec:m-benchmark]{Methods}). DermLIP PanDerm was closest on IAD and PH2, while MAKE and MONET varied more across cohorts.

Table~\ref{tab:training_free_benchmark} also lists published results from the SIIM ensemble and other methods. These provide context, not a direct ranking, because their datasets, protocols and diagnostic tasks differ from ours.

\begin{table}[!htbp]
\caption{\textbf{Training-free melanoma discrimination across three dermoscopy atlases.} Underlined values are transcribed from the cited source. Locally measured sensitivity and specificity use a post-hoc Youden's $J$ maximum for each method and cohort. The fully local \TraceM\ configuration is bolded.}
\label{tab:training_free_benchmark}
\centering
\scriptsize
\setlength{\tabcolsep}{1.4pt}
\begin{tabular*}{\textwidth}{@{}>{\raggedright\arraybackslash}p{0.240\textwidth}>{\centering\arraybackslash}p{0.0955\textwidth}>{\centering\arraybackslash}p{0.0655\textwidth}>{\centering\arraybackslash}p{0.0655\textwidth}>{\centering\arraybackslash}p{0.0955\textwidth}>{\centering\arraybackslash}p{0.0655\textwidth}>{\centering\arraybackslash}p{0.0655\textwidth}>{\centering\arraybackslash}p{0.0955\textwidth}>{\centering\arraybackslash}p{0.0655\textwidth}>{\centering\arraybackslash}p{0.0655\textwidth}@{}}
\toprule
 & \multicolumn{3}{c}{IAD / Derm7pt} & \multicolumn{3}{c}{PH2} & \multicolumn{3}{c}{DERM12345} \\
\cmidrule(lr){2-4}\cmidrule(lr){5-7}\cmidrule(lr){8-10}
Method & AUROC & Se & Sp & AUROC & Se & Sp & AUROC & Se & Sp \\
\midrule
\multicolumn{10}{@{}l}{\textit{TRACE-Mel configurations and ADAE CNN}} \\
\textbf{\TraceM\ (local qwen3.6)} & \textbf{0.923} & \textbf{83.2} & \textbf{88.1} & \textbf{0.962} & \textbf{97.3} & \textbf{87.9} & \textbf{0.980} & \textbf{91.5} & \textbf{97.2} \\
\TraceM\ (Claude Haiku 4.5) & 0.930 & 86.4 & 86.8 & 0.953 & 89.2 & 94.3 & 0.981 & 94.7 & 91.5 \\
\TraceM\ (GPT-5.4-nano) & 0.911 & 84.8 & 84.3 & 0.943 & 94.6 & 84.3 & 0.953 & 90.4 & 91.5 \\
ADAE CNN & 0.924 & 84.0 & 88.4 & 0.966 & 97.3 & 87.9 & 0.964 & 95.7 & 84.9 \\
\addlinespace
\multicolumn{10}{@{}l}{\textit{Public-weight methods evaluated locally}} \\
DermLIP PanDerm\cite{yan2025derm1m} & 0.904 & 90.5 & 74.9 & 0.961 & 95.0 & 86.9 & 0.948 & 79.8 & 94.3 \\
MAKE\cite{xie2025make} & 0.869 & 86.5 & 75.4 & 0.859 & 85.0 & 78.8 & 0.952 & 91.5 & 93.4 \\
MONET\cite{kim2024monet} & 0.769 & 77.0 & 64.7 & 0.919 & 82.5 & 86.9 & 0.926 & 90.4 & 84.0 \\
\addlinespace
\multicolumn{10}{@{}l}{\textit{Source-reported methods}} \\
EviScreen-TF$^{\ddagger}$\cite{lian2026eviscreen} & -- & -- & -- & -- & -- & -- & \underline{0.972} & -- & -- \\
Maron ResNet50 (ISIC)\cite{maron2021segmentation} & -- & -- & -- & \underline{0.947} & \underline{90.5} & \underline{82.4} & -- & -- & -- \\
DermFM-Zero\cite{yan2026dermfmzero} & -- & -- & -- & \underline{0.929} & \underline{92.4} & -- & -- & -- & -- \\
SIIM-90 ensemble\cite{frederickson2026gptfusion} & \underline{0.924} & \underline{85.2} & \underline{88.0} & -- & -- & -- & -- & -- & -- \\
GPT Fusion (LLM arbiter)\cite{frederickson2026gptfusion} & \underline{0.923} & \underline{85.2} & \underline{87.5} & -- & -- & -- & -- & -- & -- \\
EPVT (ISIC 2019)\cite{yan2023epvt} & \underline{0.837} & -- & -- & \underline{0.919} & -- & -- & -- & -- & -- \\
Al-masni multi-task (ISIC)\cite{almasni2024unified} & -- & -- & -- & -- & \underline{85.0} & \underline{84.4} & -- & -- & -- \\
ExpLICD best few-shot (Mistral/\allowbreak{}MMed-Llama3)\cite{patricio2025twostep} & -- & \underline{67.3} & \underline{92.2} & -- & \underline{79.4} & \underline{90.7} & -- & -- & -- \\
GPT-4 prompted\cite{perlmutter2025gptfour} & -- & -- & -- & -- & \underline{52.5} & \underline{68.8} & -- & -- & -- \\
ResNeXt-101 (ISIC)\cite{munia2025dermdiff} & \multicolumn{3}{c}{\underline{0.63--0.77$^{\dagger}$}} & -- & -- & -- & -- & -- & -- \\
\bottomrule
\end{tabular*}
\footnotetext{Se and Sp are sensitivity and specificity in percent(\%). $^{\dagger}$Range across the source's predicted skin-tone strata, not an interval. $^{\ddagger}$Screens any malignant category against benign, a broader task.}
\end{table}

\subsection{Local versus online arbitration: No consistent advantage from online arbiters}\label{sec:local}
Our result in Table~\ref{tab:training_free_benchmark} shows that neither online arbiter had consistently higher observed AUROC than the local configuration across the three cohorts. We separately compared the full framework with the ADAE CNN used in its CNN classifier channel. TRACE-Mel had similar observed AUROCs on IAD and PH2 and a 0.016 higher AUROC on DERM12345. Unlike the stand-alone ADAE CNN, TRACE-Mel also retains the findings, measurements, precedents and written explanation behind each assessment.

\begin{figure}[!htbp]
\centering
\includegraphics[width=\linewidth]{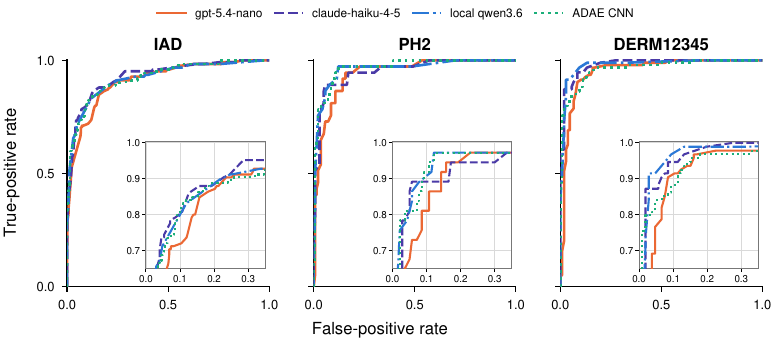}
\caption{\textbf{Receiver operating characteristic (ROC) comparison of local and online TRACE-Mel with the ADAE CNN.} IAD, PH2 and DERM12345 are shown in separate panels with upper-left ROC regions inset. Each cohort compares local qwen3.6, Claude Haiku 4.5, GPT-5.4-nano and the ADAE CNN on identical cases.}
\label{fig:v7roc}
\end{figure}

Fig.~\ref{fig:v7roc} shows the receiver operating characteristic (ROC) curves for the three arbiters and the ADAE CNN across the three cohorts.

TRACE-Mel ran on a single workstation, with the local arbiter occupying \vLocalVram\,GB on one \vLocalGpu\ graphics processing unit (GPU). Median recorded times per call were \vDeployVlmSec\,s for structured visual extraction, \vDeployRetSec\,s for retrieval and \vDeployArbSec\,s for final arbitration. These are separate stage measurements, not an end-to-end runtime. Neither the image nor the derived evidence prompt leaves the workstation in the local configuration.

\subsection{Evidence-channel evaluation: agreement between TRACE-Mel and clinician annotation}\label{sec:channels}
IAD's structured clinician reading lets us evaluate the evidence channels rather than only the final melanoma score (Table~\ref{tab:channel_evaluation_iad}; \hyperref[sec:m-channel-eval]{Methods}). Overall agreement across these feature--image comparisons was \vSevenFeatureAgreementPrecise. Agreement varied by feature, from \vGtVlmFeatWorstVal\ for \vGtVlmFeatWorst\ to \vGtVlmFeatBestVal\ for \vGtVlmFeatBest. Table~\ref{tab:channel_evaluation_iad} also reports agreement for diagnosis and management.

Our modified score had a mean absolute error (MAE) of \vModifiedTdsMaePrecise\ points relative to the clinician-recorded TDS, and the two scores were positively associated (Table~\ref{tab:channel_evaluation_iad}).

Each evidence channel could distinguish melanoma on its own. On IAD, the CNN classifier had the highest AUROC, followed by the VLM melanoma-risk score, modified ABCD/TDS and retrieval (Table~\ref{tab:channel_evaluation_iad}).

\begin{table*}[!htbp]
\centering
\caption{\textbf{IAD evidence-channel evaluation before arbitration.} Comparison with clinician readings and stand-alone melanoma discrimination answer different questions. Only the VLM and diameter-based ABCD/TDS channels have a structured clinician reference. All four channels can be evaluated against the melanoma label.}
\label{tab:channel_evaluation_iad}
\footnotesize
\setlength{\tabcolsep}{2pt}
\begin{tabular*}{\textwidth}{@{\extracolsep{\fill}}>{\raggedright\arraybackslash}p{0.16\textwidth}>{\raggedright\arraybackslash}p{0.18\textwidth}>{\raggedright\arraybackslash}p{0.38\textwidth}>{\centering\arraybackslash}p{0.18\textwidth}@{}}
\toprule
Channel & Channel-specific reference & Clinician-reference result on curated IAD & Stand-alone AUROC on IAD \\
\midrule
Structured VLM findings & Clinician seven-point checklist & 2,429/3,780 exact feature matches (64.3\%; 33.9--89.6\% across features); diagnosis 78.7\%; management 66.5\% & 0.812 (0.768--0.853) \\
Modified ABCD/TDS & Clinician-recorded ABCD/TDS & Pearson $r=0.530$; Spearman $\rho=0.521$; MAE 1.195 points & 0.807 (0.763--0.847) \\
Precedent retrieval & No channel-specific clinician reference & -- & 0.757 (0.709--0.805) \\
CNN classifier & No channel-specific clinician reference & -- & 0.924 (0.893--0.950) \\
\bottomrule
\end{tabular*}
\par\vspace{4pt}
\begin{minipage}{\textwidth}
\scriptsize\textit{Note.} The clinician-reference rows use one structured reading per image. MAE denotes mean absolute error; $r$ and $\rho$ denote Pearson and Spearman correlation coefficients, respectively. Seven-point agreement is the proportion of individual feature decisions that match the clinician reading, not agreement of the total checklist score. The modified TDS replaces differential structures with diameter as its fourth component, so the two TDS measures are related but different scores. Parentheses in the stand-alone AUROC column give 95\% confidence intervals (CIs) from 4,000 image-level bootstrap resamples on the same valid images used for the final four-system benchmark.
\end{minipage}
\end{table*}

\subsection{Evidence-channel ablation: Each channel provides complementary, cohort-dependent contributions}\label{sec:ablation}
\begin{figure}[!htbp]
\centering
\includegraphics[width=\linewidth]{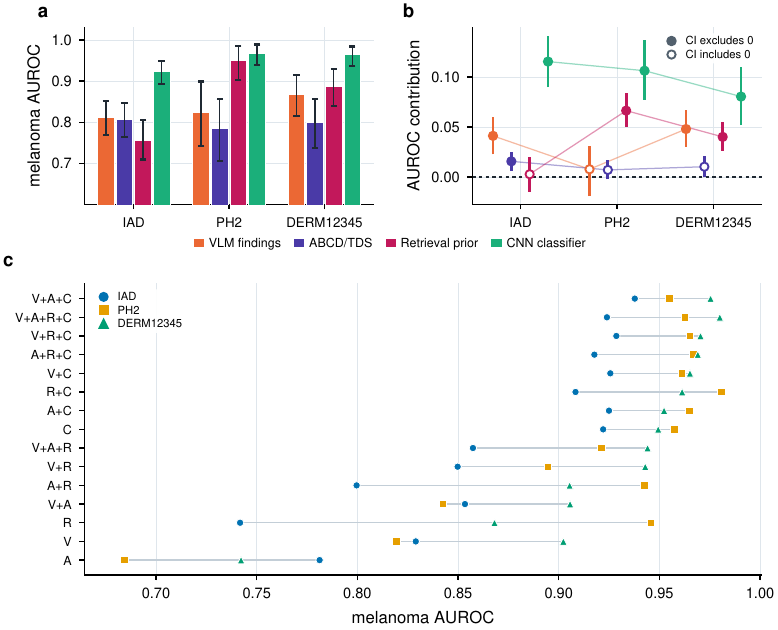}
\caption{\textbf{Evidence-channel performance and contribution across cohorts.} \textbf{a} Stand-alone melanoma AUROC for the four channels, with 95\% confidence intervals (CIs). \textbf{b} Average AUROC change when adding each channel to combinations of the other channels, matching images within each comparison. Bars show pointwise 95\% CIs. \textbf{c} AUROC for all 15 non-empty channel combinations (V, VLM; A, ABCD/TDS; R, retrieval; C, CNN classifier). AUROC values for each combination are in Supplementary Table~\ref{tab:ablation}}
\label{fig:channels}
\end{figure}

Our results show that the CNN classifier had the largest positive contribution on all three cohorts (Fig.~\ref{fig:channels}; \hyperref[sec:m-ablation]{Methods}). The remaining channels contributed differently across cohorts. The VLM contributed positively on IAD and DERM12345, retrieval on PH2 and DERM12345, and modified ABCD/TDS on IAD.

The combination with the highest observed AUROC differed across cohorts. VLM, ABCD/TDS and CNN classifier had the highest AUROC on IAD. Retrieval and CNN classifier were highest on PH2. On DERM12345, the full four-channel configuration had the highest AUROC (Supplementary Table~\ref{tab:ablation}).

TRACE-Mel also returned predictions when some channels were omitted. We retain all four channels in the full configuration so that their evidence is available for inspection.

\subsection{Case-level audit: Inspectable evidence behind each assessment}\label{sec:auditability}
Each prediction record lets readers inspect the visual findings, lesion measurements, retrieved precedents and CNN classifier score alongside the arbiter's assessment and explanation. The recorded sources help readers trace where the channels agree or disagree.

\begin{figure}[!htbp]
\centering
\includegraphics[width=\linewidth]{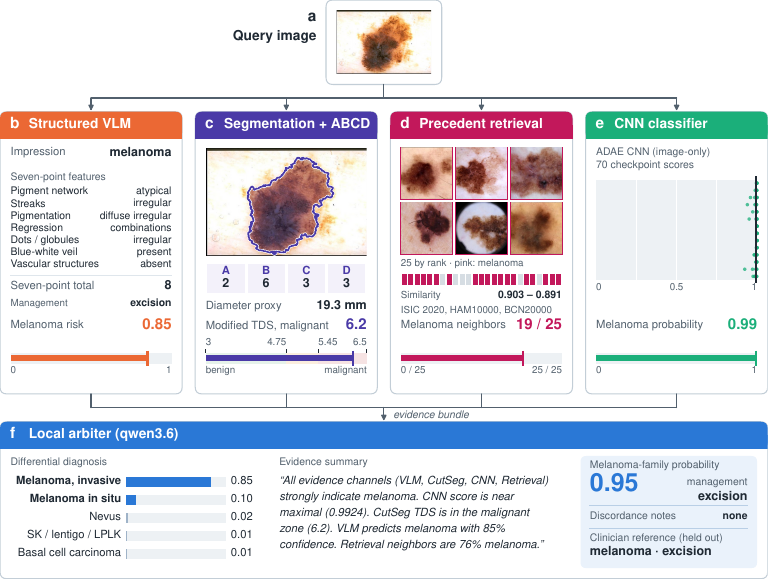}
\caption{\textbf{Prediction record for one IAD-derived melanoma.}
In panel \textbf{e}, each row represents a model configuration and each dot a fold. SK, seborrheic keratosis; LPLK, lichen planus-like keratosis; CutSeg, ABCD/TDS channel.}
\label{fig:auditability}
\end{figure}

Fig.~\ref{fig:auditability} shows a complete record for an IAD-derived melanoma. The arbiter's diagnosis and management agree with the clinician reference, and the VLM matches six of the seven clinician-recorded feature labels. Supplementary Fig.~\ref{fig:supp-cases} shows eight further records, including single-channel disagreements and incorrect final assessments.

\section{Discussion}\label{sec:discussion}
TRACE-Mel combines training-free melanoma assessment with evidence that can be reviewed alongside the final prediction. Our fully local configuration achieved an AUROC above 0.92 on all three cohorts without cohort-specific neural-model training or prompt tuning (Table~\ref{tab:training_free_benchmark}). The ADAE CNN had similar AUROCs on IAD and PH2. On DERM12345, TRACE-Mel had the higher AUROC.

The other methods in Table~\ref{tab:training_free_benchmark} showed why performance on one dataset may not carry over to another. DermLIP PanDerm was close to local TRACE-Mel on PH2 (AUROC 0.961 versus 0.962), but had lower AUROCs on IAD and DERM12345. MAKE had the highest AUROC on DERM12345 among the three public-weight models, while MONET performed much better on PH2 than on IAD. These results suggest that we cannot choose a model for a new dataset based only on its performance elsewhere. We kept the results reported in other studies separate because they used different cohorts and evaluation protocols.

We then compared the systems at the 90\% and 95\% sensitivity targets. On IAD, TRACE-Mel flagged fewer lesions than the ADAE CNN at the 90\% target while missing the same number of melanomas. At the 95\% target, the balance changed. Among images scored by both systems, TRACE-Mel flagged 331 lesions and missed 4 melanomas, whereas the CNN flagged 290 lesions and missed 6. Reviewing every flagged lesion would therefore require 41 additional reviews with TRACE-Mel, while allowing us to detect two additional melanomas. These results show the practical balance between detecting more melanomas and reviewing more lesions at a chosen sensitivity target.

To compare local and online arbiter performance and to examine if local small LLM (qwen3.6 in our case) can compete with online AI models accessed through application programming interfaces (APIs), we provided each model with the same text evidence bundle within each cohort. We found that the two online arbiters did not have consistently higher observed AUROC compared to the local deployed model. This supports the feasibility of local processing and gives a hospital direct control over the data flow for patient privacy.

To understand the evidence-channel performance, we performed a comprehensive ablation sweep. The CNN classifier was the strongest stand-alone channel on IAD and had the largest marginal contribution in every cohort. This is reasonable given the ADAE CNN's training on dermoscopic image classification. Future work could evaluate a stronger CNN ensemble or Transformer-based classifier as a replacement for ADAE as the lesion classification model improves. The other three channels (VLM, ABCD/TDS and retrieval) contributed differently across the three datasets. As shown in Fig.~\ref{fig:channels}, the combination with the highest AUROC differed between cohorts, and the full four-channel combination was highest only on DERM12345. The VLM, ABCD/TDS and CNN combination (V+A+C) had the highest mean AUROC across the three cohorts, slightly above the full combination (See Supplementary Table~\ref{tab:ablation}). 

However, the result above does not mean that the retrieval channel should be dropped. Our reference database was built from public datasets (Table~\ref{tab:datasets}), and retrieval contributed more to AUROC on PH2 and DERM12345 than on IAD (Fig.~\ref{fig:channels}b). Visually, IAD lesion images appear more distinct in framing and overall appearance, while PH2 and DERM12345 look more similar to each other. These differences may make it harder to retrieve useful reference cases for IAD/Derm7pt from the public archive. These observations suggest that a reference archive more closely matched to the query images may provide more useful precedents. Hospitals and clinics could test this by building reference archives from diagnosed cases acquired with their own devices and protocols, then evaluating retrieval on separate patients.

TRACE-Mel keeps evidence generation separate from the final arbiter, so the channels can be used in different combinations. We obtained predictions with one, two or three channels in the ablation study without retraining any component. This allows the framework to use the available evidence rather than requiring all four records. Some other competing methods that provide skin lesion interpretations, like CptAFT usually rely on fine-tuning their model using target-dataset images \cite{zhu2026cptaft}. We evaluated these channel combinations without target-cohort neural-model fine-tuning. This is a practical advantage when local training annotations are unavailable.

In the IAD evidence-channel evaluation, the VLM achieved \vSevenFeatureAgreementPrecise\ exact agreement with clinician-recorded seven-point feature labels. Agreement was highest for \vGtVlmFeatBest\ and lowest for \vGtVlmFeatWorst\ (Table~\ref{tab:channel_evaluation_iad}). This suggests that presence-or-absence judgments may be easier for the model than distinguishing regular from irregular patterns. The ABCD analysis is also sensitive to component estimation. For example, asymmetry has the largest coefficient in the TDS calculation (1.3), and clinicians assign asymmetry scores of 0, 1 or 2. Holding the other components fixed, a one-category difference changes the TDS by 1.3 points, which is even slightly more than the observed MAE of \vModifiedTdsMaePrecise\ points. Any minor segmentation inaccuracies may also affect the derived shape, border and color measurements. Even then, the automated TDS was still positively correlated with the clinician-recorded score across the cohort. Future work includes refining our VLM prompting and the ABCD component measurements using additional annotated datasets.

The current version of TRACE-Mel does not contain a temporal evidence channel. In future work, we would like to align multiple visits and analyze lesion growth over time as another source of evidence for the final LLM arbiter. This would require consistent scale and time-interval handling and evaluation on separate patients.

TRACE-Mel shows that a training-free, fully local pipeline can achieve strong melanoma discrimination on three dermoscopy cohorts (AUROC \vBenchQwenIadAuroc, \vBenchQwenPhTwoAuroc\ and \vBenchQwenDermTwelveAuroc) while providing the evidence behind every assessment. It runs on a single workstation and uses public models, so clinics and hospitals could evaluate this setup on their own dermoscopy images with patient data staying on site. Our proposed work is a step towards assisting dermatological assessment of skin lesions with locally deployable, modular components that could support future tasks such as analyzing and assessing hundreds of lesions from a single patient's total-body photography scan \cite{kurtansky2025tbp,soyer2025tbp}. Our future work includes refining the algorithms for each individual evidence channel, integrating our own lesion evolution tracking evidence channel, and evaluating agreement between dermatologists and the assessments generated by our system.

\section{Methods}\label{sec:methods}
\subsection{Overview}\label{sec:m-overview}
We designed TRACE-Mel to keep evidence generation separate from the final LLM assessment (Fig.~\ref{fig:overall_pipeline}). Its four channels provide structured VLM findings, segmentation-derived ABCD measurements, multimodal precedent retrieval and a melanoma score from a CNN classifier. We stored each channel's output separately and passed these records to the LLM arbiter. The arbiter could then consider the evidence from each source, including missing or conflicting information. If a channel was unavailable, its record could be omitted. We tested every non-empty subset of the four channels.

\subsection{Evaluation cohorts}\label{sec:m-data}
We evaluated TRACE-Mel on three public dermoscopy cohorts: IAD, PH2 and a cohort constructed from DERM12345 (Table~\ref{tab:datasets}). We used dermoscopic images only and applied the same benchmark analysis to each cohort. The published release sizes in Table~\ref{tab:datasets} describe the full public datasets; the retrieval index is documented separately.

\begin{table*}[!t]
\centering
\caption{\textbf{Datasets and roles in this study.}}
\label{tab:datasets}
\footnotesize
\setlength{\tabcolsep}{3pt}
\begin{tabular*}{\textwidth}{@{\extracolsep{\fill}}>{\raggedright\arraybackslash}p{0.25\textwidth}>{\raggedright\arraybackslash}p{0.14\textwidth}>{\raggedright\arraybackslash}p{0.27\textwidth}>{\centering\arraybackslash}p{0.10\textwidth}>{\centering\arraybackslash}p{0.11\textwidth}@{}}
\toprule
Dataset & Image type & Role in this study & Published count & Melanoma $n$ (\%) \\
\midrule
IAD / Derm7pt\cite{kawahara2019derm7pt} & Dermoscopy + clinical & Primary evaluation; retrieval for other cohorts & 1,011 & 252 (24.9\%) \\
PH2\cite{mendonca2013ph2} & Dermoscopy & External evaluation; retrieval for other cohorts & 200 & 40 (20.0\%) \\
DERM12345\cite{yilmaz2024derm12345} & Dermoscopy & Constructed external evaluation; retrieval for other cohorts & 12,345 & 400 (3.2\%) \\
\addlinespace
ISIC 2020\cite{rotemberg2021patientcentric} & Dermoscopy & Retrieval; prior ADAE CNN training source & 33,126 & 584 (1.8\%) \\
BCN20000\cite{bcn20000} & Dermoscopy & Retrieval; prior ADAE CNN training source & 18,946 & -- \\
HAM10000\cite{tschandl2018ham10000} & Dermoscopy & Retrieval; prior ADAE CNN training source & 10,015 & 1,113 (11.1\%) \\
PAD-UFES-20\cite{pacheco2020padufes} & Clinical & Retrieval only & 2,298 & 52 (2.3\%) \\
\bottomrule
\end{tabular*}
\par\vspace{4pt}
\begin{minipage}{\textwidth}
\scriptsize\textit{Note.} Published counts describe full source releases, not analysis denominators. IAD counts are lesion cases; other rows count images. A dash marks a melanoma count not reported for the full BCN20000 collection.
\end{minipage}
\end{table*}

Our CNN classification channel uses the released ADAE weights, which were trained on the combined ISIC 2018, 2019 and 2020 releases. We did not train or fine-tune neural models or tune prompts on any of the three evaluation cohorts in this study.

The IAD registry contains the same 1{,}011 lesion cases distributed publicly as the seven-point release \cite{kawahara2019derm7pt}. We selected one dermoscopic image from each of the \vTenCasesWithDermoscopic\ melanocytic cases. An independent dermatologist review excluded \vTenCuratedDropped\ images as invalid, leaving \vTenCuratedCohort\ images. Since our local IAD version also records dermatologist-annotated seven-point feature labels and the ABCD and TDS score, IAD is our only cohort that permits clinician-reference comparisons of the evidence channels.

PH2 \cite{mendonca2013ph2} contributes \vExtPhTwoN\ images, including \vExtPhTwoMel\ melanomas. For DERM12345 \cite{yilmaz2024derm12345}, we selected 200 images using a fixed random seed, giving 94 melanoma and 106 nevus images. We chose that class balance to include more melanoma cases rather than reproduce the source prevalence.

It is worth noting that for our retrieval channel, each query cohort excluded its own source archive from the reference index, so no cohort could retrieve its own images as precedents.

\subsection{Structured VLM feature extraction}\label{sec:m-vlm}
The VLM channel converts a single lesion image into a structured dermatology record that the arbiter reads as descriptive evidence, not as a decision. We used a locally hosted open-weight vision--language model with 36 billion parameters (Qwen3.6) for the evaluated runs.

The model receives one dermoscopic image per request together with an instruction prompt. The instruction was identical for all cohorts and images and was predetermined before we evaluated it on the three cohorts. It requests the model to analyze visible features based on the image and respond using a closed answer vocabulary in Extensible Markup Language (XML) format for simple parsing.

The requested record includes several sections: an image-level descriptor section (image type, image quality, artifacts, skin tone, hair presence), a lesion-level descriptor section (lesion count, lesion color, lesion asymmetry, chaos and clues), and a section analyzing the seven Derm7pt features \cite{argenziano1998sevenpoint,argenziano2011sevenpoint}. We queried the model once per image with temperature 0.1 and an 8{,}192-token generation limit.

We created our own parser to extract each tagged section from the VLM outputs and checked every field against its allowed vocabulary. A record was counted as valid only if the description sections and the seven-point features were parsed properly. Since the VLM model may not always comply with the input prompt, invalid records were treated as missing channel outputs and excluded from the affected evaluation.

\subsection{Segmentation and deterministic ABCD analysis}\label{sec:m-abcd}
The segmentation channel measures lesion shape, border, color and size. We first resized images to 480 pixels and applied ImageNet normalization. We then apply feature extraction using a vision transformer with a base architecture and 16-pixel patches (ViT-B/16). The model was pretrained by self-distillation with no labels (DINO) \cite{dosovitskiy2020vit,caron2021dino}. We used its 768-dimensional final-block key descriptors for spectral segmentation \cite{melaskyriazi2022deepspectral}. The segmentation graph combined similarity in the learned features with similarity in red--green--blue (RGB) color and spatial position. We represented color and position with a $k_{\mathrm{seg}}$-nearest-neighbor graph, where $k_{\mathrm{seg}}$ is the neighborhood size. Its affinity matrix is $W=W_{\mathrm{feat}}+5W_{\mathrm{color}}$, where $W_{\mathrm{feat}}$ and $W_{\mathrm{color}}$ denote feature and color--spatial affinities.

We evaluated eight candidate masks obtained from both signs of four nontrivial eigenvectors. After quality control, we refined the selected mask with a dense conditional random field \cite{krahenbuhl2011crf}, retained its largest connected component and filled holes.

We calculate asymmetry, border irregularity \cite{jaworek2015border}, color variation and a lesion-size proxy using the segmented mask and available diameter metadata. We adopt a diameter-based computational ABCD formulation \cite{jaworek2012abcd,ali2020abcdsurvey}, in which D denotes lesion diameter. The clinical 6\,mm criterion provides a size reference \cite{abbasi2004abcd}. In our implementation, diameter is represented by a continuous component score $S_D\in[1,5]$. 

We compute a diameter-based total dermoscopy score (TDS) as $\mathrm{TDS}=1.3S_A+0.1S_B+0.5S_C+0.5S_D$, where $S_A\in[0,2]$, $S_B\in[0,8]$, $S_C\in[1,6]$ and $S_D\in[1,5]$ denote asymmetry, border, color and diameter component scores, respectively \cite{jaworek2012abcd,ali2020abcdsurvey}. The channel records the individual component scores and their weighted total. We provide the score-band labels (below 4.75 (benign), 4.75--5.45 (suspicious), and above 5.45 (melanoma)) to the arbiter as reference evidence from this channel. This diameter-based formulation differs from the clinician-recorded Stolz TDS, whose fourth component represents differential structures \cite{stolz1994abcd}.

\subsection{Multimodal precedent retrieval}\label{sec:m-retrieval}
The retrieval channel finds diagnosed cases from the database that are similar to the query using both the image and available metadata. Our reference collection included IAD/Derm7pt, ISIC, PH2, HAM10000, BCN20000 and DERM12345, together with smartphone clinical images from PAD-UFES-20 \cite{kawahara2019derm7pt,rotemberg2021patientcentric,mendonca2013ph2,tschandl2018ham10000,pacheco2020padufes,bcn20000,yilmaz2024derm12345}. We removed any duplicated images we found between different datasets.

For each reference record from our database, we concatenated separately normalized 512-dimensional DermLIP image and 512-dimensional BiomedCLIP text embeddings \cite{yan2025derm1m,zhang2025biomedclip}. We calculate the query vector using $Q=\mathrm{concat}(0.7\,E_v/\|E_v\|,\,0.3\,E_t/\|E_t\|)$, where $Q$ is the query vector, $E_v$ and $E_t$ are image and text embeddings, with a heavier weight towards the image. Here, $\mathrm{concat}$ denotes concatenation and $\|\cdot\|$ denotes the Euclidean norm.

Our IAD images come with patient metadata so we formed query text from locally held age, sex and anatomical sites for text embeddings. PH2 and DERM12345 lacked these fields, so we marked them as unknown using the engine's fixed representation for missing metadata. In this study, we return 25 neighbors per query. We also ensured that for each dataset we used for evaluation, that dataset itself is excluded from their own retrieval query corpus to prevent any data contamination. 
We recorded the 25 nearest retrieved cases for each query. The arbiter received aggregate diagnosis counts and the melanoma fraction across these cases, together with the diagnoses, source datasets and similarity scores of the five closest precedents. Since we are retrieving data from the full database where malignant cases are usually very rare, we added guidance for the LLM arbiters to take class imbalance into consideration when assessing the retrieval evidence.

\subsection{CNN classifier channel}\label{sec:m-cnn}
We used the released ADAE CNN ensemble \cite{ha2020siim} as our model for our CNN classifier channel. The released ensemble was trained on the ISIC 2018, 2019 and 2020 releases with five-fold cross-validation over the pooled data \cite{ha2020siim}. We applied the released weights without any further training and applied the same preprocessing and test-time augmentation.

Our evaluated ADAE CNN takes the mean of the melanoma softmax probabilities from those checkpoints. We passed this continuous melanoma score to the arbiter for melanoma assessment.

\subsection{Final LLM arbiter}\label{sec:m-arbiter}
The arbiter reads only the structured text bundle. It returns five candidate diagnoses with continuous probabilities, a melanoma-family probability, a management recommendation, an evidence summary, reasoning and notes on conflicting evidence. We used the melanoma-family probability as the score for quantitative evaluation in this paper. This probability score was also used to calculate Youden J and the corresponding sensitivity and specificity.

In this work, we compared three general-purpose instruction models: local qwen3.6, gpt-5.4-nano and claude-haiku-4-5. We used temperature zero for all models. Locally, the model used was from Ollama with tag \texttt{qwen3.6:latest}, a 36.0-billion-parameter \texttt{qwen35moe} model quantized as Q4\_K\_M. \vTenNumPredict-token generation limit was used and the process was run on a single 24\,GB GPU. We ran the online models through their providers' text-completion interfaces. 
The online arbiters received the same text evidence as the local arbiter after removal of image bytes, local paths, filenames and identifiers. Query metadata was not forwarded. 

Although the LLM arbiter also provided management recommendations, evidence summaries, reasoning and discordance notes, we did not evaluate the correctness of these outputs because dermatologist reference assessments were unavailable across all three evaluation datasets. This remains future work.

\subsection{Benchmark evaluation and comparators}\label{sec:m-benchmark}
Our primary evaluation compared three TRACE-Mel configurations, which differ only in the arbiter model, against the stand-alone ADAE CNN on all three cohorts. AUROC was the primary metric, with sensitivity and specificity reported at each method's own Youden operating point (Table~\ref{tab:training_free_benchmark}).

We also evaluated three dermatology VLMs, DermLIP PanDerm, MAKE and MONET \cite{yan2025derm1m,xie2025make,kim2024monet}, on the same cohorts. Each model was applied zero-shot from its released weights using their published class-prompt template, with melanoma as the positive class and nevus as the negative class. Performance estimates used valid outputs, and the valid-image sets may differ for some methods. Sensitivity and specificity were evaluated at each method's own post-hoc Youden operating point. The values in Table~\ref{tab:training_free_benchmark} are our measurements and results transcribed from other studies are listed separately.

The remaining rows of Table~\ref{tab:training_free_benchmark} are directly transcribed from their sources and reports and were not re-run here. Their cohorts, splits, thresholds and diagnostic tasks may differ from ours, so they provide context and references rather than a strict ranking.

We recorded stage timings for structured visual extraction, retrieval and local arbitration on one workstation using a single GPU. We report the median recorded time per call for each stage.

\subsection{Evidence-channel evaluation}\label{sec:m-channel-eval}
We evaluated the evidence channels in two ways. First, we compared their outputs with clinician annotations, which were available only for IAD. For each image, we compared each of the seven VLM feature labels with the clinician's label. Overall agreement was the unweighted proportion of matching labels across \vSevenDecisionCount\ comparisons. We also compared the VLM diagnostic family and management category with the recorded annotations. For the ABCD channel, we compared the automated TDS with the clinician-recorded TDS using Pearson correlation, Spearman correlation and mean absolute error (MAE).

Second, we measured how well each channel distinguished melanoma on its own. We used the same IAD images as the final four-system benchmark, with valid scores from all four channels. The VLM score was its explicit melanoma-risk probability. The retrieval score was the unweighted fraction of returned neighbors mapped to melanoma, using up to 25 neighbors. Table~\ref{tab:channel_evaluation_iad} reports the stand-alone channel AUROCs.

\subsection{Matched images and missing outputs}\label{sec:m-arbiter-eval}
We attempted to process every image in each cohort with every method and channel combination. Responses with processing failures and parsing failures were dropped for the affected method or channel. Each analysis used the images satisfying its required-output criteria. Image counts at selection and analysis stages are summarized in Supplementary Table~\ref{tab:analysis_counts}.

\subsection{Evidence-channel ablation study}\label{sec:m-ablation}
We evaluated all 15 non-empty combinations of the four channels with the local qwen3.6 arbiter. We did not evaluate a zero-channel condition, which would provide no evidence to the arbiter. Each combination's AUROC uses its available valid responses; output availability varied across combinations in IAD and PH2.

To evaluate a channel's contribution, we compared combinations that differ only in that channel. For example, adding VLM results to the CNN classifier channel measures the change from classifier evidence alone to evidence from both channels. Each channel has seven such comparisons. We recorded these seven comparisons and averaged the resulting AUROC changes. This average was the channel's mean marginal contribution reported in Fig.~\ref{fig:channels}b.

\subsection{Metrics and statistical analysis}\label{sec:m-stats}
We report AUROC, sensitivity and specificity for all three cohorts, with AUROC as the primary metric. Overall accuracy was not a part of our selected metrics because the reported accuracy can remain high in a predominantly non-melanoma dataset even when many melanomas are missed \cite{maierhein2024metrics}. In this work, we also report 95\% CIs to describe uncertainty \cite{varoquaux2022failures}.

For secondary descriptive analyses, we chose a threshold separately for each method and cohort after obtaining the scores. We maximized Youden's $J(t)=\mathrm{sensitivity}(t)+\mathrm{specificity}(t)-1$, where $t$ is the decision threshold. This criterion gives sensitivity and specificity equal weight \cite{hilden2010youdencost}. Table~\ref{tab:training_free_benchmark} reports sensitivity and specificity at these thresholds.

We also examined thresholds targeting at least 90\% or 95\% sensitivity because missing melanoma is particularly concerning in clinical practice \cite{haenssle2018man,menzies2023proveai}. For each target, we selected the threshold with the highest specificity among those meeting the sensitivity requirement. If specificity was tied, we selected the threshold with higher sensitivity. These thresholds were also selected and evaluated on the same cohort.

We estimated how many lesions would be excised per melanoma detected if every positive prediction led to excision. This number needed to excise (NNE) is a hypothetical estimate \cite{marchetti2020nnb}. We calculated it as $(\mathrm{TP}+\mathrm{FP})/\mathrm{TP}$, where TP and FP are the true-positive and false-positive counts.

We calculated 95\% CIs by image-level bootstrap resampling (\vBootReps\ resamples, fixed seed), resampling melanoma and non-melanoma images separately for AUROCs and resampling the compared scores jointly for the ablation study. We generated one LLM response per image and configuration with fixed settings, so these intervals describe uncertainty from sampling images.
The ablation intervals were exploratory and were not adjusted for multiple comparisons.

\backmatter

\section*{Ethics}
Ethics approval was not required for this retrospective analysis of existing dermoscopic images and clinician annotations. No participants were recruited, and no clinical intervention was performed.

\section*{Data availability}
The source image datasets are public research releases available from their original distributors under their respective access and license terms. Evaluation images come from the seven-point release of the Interactive Atlas of Dermoscopy \cite{kawahara2019derm7pt}, PH2 \cite{mendonca2013ph2} and DERM12345 \cite{yilmaz2024derm12345}. The clinician-recorded IAD diameter field and related clinical annotations are not redistributed.

\section*{Code availability}
Code will be made available at \url{https://github.com/AxDante/TRACE_Mel}.

\section*{Acknowledgements}
Phase I of National Science Foundation (NSF) Small Business Technology Transfer (STTR) grant 2127051, Phase II of NSF STTR grant 2335086, and Phase I National Institutes of Health (NIH)/National Institute of Biomedical Imaging and Bioengineering (NIBIB) STTR grant R41EB032304.

\section*{Author contributions}
P.K. and W.H. conceived and designed the study. P.K. developed the framework, conducted the experiments, and performed analyses. W.H., D.T. and M.A. contributed to conceptualization and methodology, and provided supervision and insights. G.A. provided clinical knowledge and dataset resources. P.K. drafted the manuscript. All authors critically revised the manuscript and approved the final version.

\section*{Competing interests}
The authors declare no competing interests.

\bmhead{Supplementary information}
Supplementary Figure~\ref{fig:supp-cases} presents the prediction gallery; Supplementary Table~\ref{tab:ablation} reports all 15 evidence-channel subsets; Supplementary Table~\ref{tab:analysis_counts} summarizes image selection and analysis counts; Supplementary Table~\ref{tab:primary_benchmark} gives primary AUROC intervals.

\FloatBarrier
\clearpage
\setcounter{table}{0}
\setcounter{figure}{0}
\renewcommand{\thetable}{S\arabic{table}}
\renewcommand{\thefigure}{S\arabic{figure}}
\renewcommand{\theHtable}{supp.\arabic{table}}
\renewcommand{\theHfigure}{supp.\arabic{figure}}
\renewcommand{\tablename}{Supplementary Table}
\renewcommand{\figurename}{Supplementary Figure}

\section*{Supplementary information}
\label{sec:supplementary}

\begin{figure}[!ht]
\centering
\includegraphics[width=\linewidth,height=0.78\textheight,keepaspectratio]{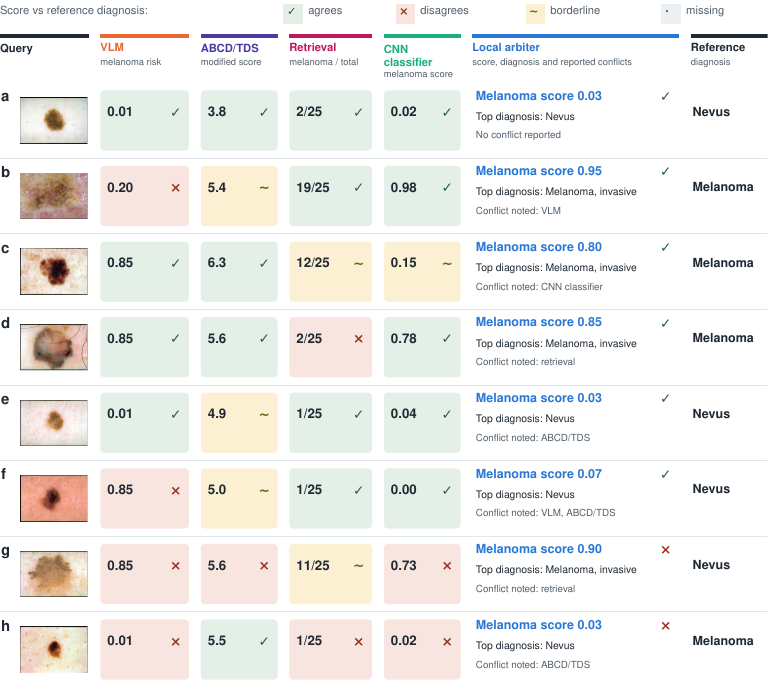}
\caption{\textbf{Eight additional IAD prediction records.} Each row pairs four evidence-channel scores and the local arbiter assessment with the reference diagnosis. The inclusive borderline display bands are 0.4--0.6 for VLM and arbiter scores, 0.10--0.25 for CNN classifier scores, 0.3--0.5 for the fraction of melanoma retrieval neighbors, and 4.75--5.45 for modified ABCD/TDS. These display bands are not the thresholds used for diagnostic performance evaluation. ``Conflict noted'' lists conflicting channels identified by the arbiter. Examples include agreement, disagreement, recovery and failure cases.}
\label{fig:supp-cases}
\end{figure}
\clearpage

\begin{table}[!htbp]
\caption{\textbf{All 15 evidence subsets with the local arbiter.} Entries give melanoma AUROC using the available valid responses for each evidence combination; x indicates a supplied channel.}\label{tab:ablation}%
\begin{tabular*}{\columnwidth}{@{\extracolsep\fill}ccccrrr@{}}
\toprule
\multicolumn{4}{@{}c@{}}{Evidence channel} &  &  &  \\
\cmidrule{1-4}
VLM & ABCD/TDS & Retrieval & \shortstack{CNN\\classifier} & IAD & PH2 & DERM12345 \\
 & & & & \footnotesize AUROC & \footnotesize AUROC & \footnotesize AUROC \\
\midrule
\multicolumn{7}{@{}l@{}}{\emph{One channel}} \\
x &  &  &  & 0.829 & 0.819 & 0.902 \\
 & x &  &  & 0.781 & 0.684 & 0.742 \\
 &  & x &  & 0.742 & 0.946 & 0.868 \\
 &  &  & x & 0.922 & 0.957 & 0.949 \\
\addlinespace
\multicolumn{7}{@{}l@{}}{\emph{Two channels}} \\
x & x &  &  & 0.853 & 0.842 & 0.906 \\
x &  & x &  & 0.850 & 0.895 & 0.943 \\
x &  &  & x & 0.926 & 0.961 & 0.965 \\
 & x & x &  & 0.800 & 0.943 & 0.905 \\
 & x &  & x & 0.925 & 0.965 & 0.952 \\
 &  & x & x & 0.908 & \textbf{0.981} & 0.961 \\
\addlinespace
\multicolumn{7}{@{}l@{}}{\emph{Three channels}} \\
x & x & x &  & 0.857 & 0.921 & 0.944 \\
x & x &  & x & \textbf{0.938} & 0.955 & 0.975 \\
x &  & x & x & 0.929 & 0.965 & 0.970 \\
 & x & x & x & 0.918 & 0.967 & 0.969 \\
\addlinespace
\multicolumn{7}{@{}l@{}}{\emph{All four channels}} \\
x & x & x & x & 0.924 & 0.963 & \textbf{0.980} \\
\botrule
\end{tabular*}
\end{table}

\begin{table}[!htbp]
\centering
\caption{\textbf{Image counts from source datasets to reported analyses.}}
\label{tab:analysis_counts}
\footnotesize
\setlength{\tabcolsep}{3pt}
\begin{tabular*}{\textwidth}{@{\extracolsep{\fill}}>{\raggedright\arraybackslash}p{0.43\textwidth}rrr@{}}
\toprule
Selection stage or analysis & IAD & PH2 & DERM12345 \\
\midrule
Published source release & 1,011 & 200 & 12,345 \\
Selected dermoscopic images before review & 544 & 200 & 200 \\
Retained evaluation cohort & 540 (126) & 200 (40) & 200 (94) \\
\addlinespace
Primary four-system benchmark & 520 (125) & 177 (37) & 200 (94) \\
DermLIP PanDerm, MAKE and MONET & 540 (126) & 200 (40) & 200 (94) \\
Full local configuration and paired CNN comparison & 528 (126) & 188 (40) & 200 (94) \\
All 15 ablation combinations (Table~\ref{tab:ablation}) & 522--540 & 188--200 & 200 \\
Matched sets for channel marginal effects & 478--479 & 168--172 & 200 \\
\bottomrule
\end{tabular*}
\par\vspace{4pt}
\begin{minipage}{\textwidth}
\scriptsize\textit{Note.} Numbers in parentheses are melanoma counts. Ranges show the smallest and largest analysis sets. The IAD source total refers to lesion cases. The analysis rows describe separate image sets. IAD clinician comparisons use 540 images, while stand-alone channel AUROCs use 520. The full local row also gives the counts for the four-channel ablation and paired CNN comparison.
\end{minipage}
\end{table}

\FloatBarrier
\clearpage
\begin{table*}[!t]
\centering
\caption{\textbf{Primary benchmark AUROCs and uncertainty.} Values are AUROC (95\% class-stratified image-level bootstrap interval) on one within-cohort set scored by all four systems. These are the primary comparison sets used in the main benchmark, rather than the larger valid-output sets for the full local ablation.}
\label{tab:primary_benchmark}
\footnotesize
\setlength{\tabcolsep}{2pt}
\begin{tabular*}{\textwidth}{@{\extracolsep{\fill}}>{\raggedright\arraybackslash}p{0.16\textwidth}>{\raggedright\arraybackslash}p{0.13\textwidth}>{\centering\arraybackslash}p{0.17\textwidth}>{\centering\arraybackslash}p{0.17\textwidth}>{\centering\arraybackslash}p{0.22\textwidth}@{}}
\toprule
System & Execution path & IAD & PH2 & Constructed DERM12345 \\
\midrule
Local qwen3.6 arbiter & Local full evidence & 0.923 (0.891--0.949) & 0.962 (0.923--0.990) & 0.980 (0.960--0.995) \\
Claude Haiku 4.5 arbiter & Online, text only & 0.930 (0.902--0.954) & 0.953 (0.912--0.985) & 0.981 (0.965--0.993) \\
GPT-5.4-nano arbiter & Online, text only & 0.911 (0.879--0.938) & 0.943 (0.902--0.974) & 0.953 (0.920--0.980) \\
Pinned ADAE CNN & Local, image only & 0.924 (0.894--0.950) & 0.966 (0.936--0.990) & 0.964 (0.938--0.985) \\
\bottomrule
\end{tabular*}
\par\vspace{4pt}
\begin{minipage}{\textwidth}
\scriptsize\textit{Note.} IAD: $n=520$ (125 melanoma); PH2: $n=177$ (37 melanoma); constructed DERM12345: $n=200$ (94 melanoma). Intervals use 4,000 class-stratified image-level bootstrap replicates with seed 20260731. These intervals describe image-sampling uncertainty, not repeated model generations or paired tests of superiority.
\end{minipage}
\end{table*}

\FloatBarrier

\end{document}